%% file: main.tex
\documentclass[conference]{IEEEtran}
\usepackage{times}

\usepackage[numbers]{natbib}
\usepackage{multicol}
\usepackage[bookmarks=true]{hyperref}
\usepackage[printonlyused]{acronym}
\usepackage{amsmath}
\usepackage{amssymb}
\usepackage{graphicx}
\usepackage{capt-of}

\acrodef{mtc}[MTC]{Moving Through Clutter}

\begin{document}

\title{\textbf{MTC 2.0:} An Immersive Data Collection System for Humanoid Tasks in Cluttered Spaces}

% You will get a Paper-ID when submitting a pdf file to the conference system
\author{\authorblockN{Beichen Wang, Malek Swilam, and Xuesu Xiao}
\authorblockA{George Mason University}}

%\author{\authorblockN{Michael Shell}
%\authorblockA{School of Electrical and\\Computer Engineering\\
%Georgia Institute of Technology\\
%Atlanta, Georgia 30332--0250\\
%Email: mshell@ece.gatech.edu}
%\and
%\authorblockA{Twentieth Century Fox\\
%\and
%\authorblockN{James Kirk\\ and Montgomery Scott}
%\authorblockA{Starfleet Academy\\
%San Francisco, California 96678-2391\\

% avoiding spaces at the end of the author lines is not a problem with
% conference papers because we don't use \thanks or \IEEEmembership

%Homer Simpson\authorrefmark{2},
%Montgomery Scott\authorrefmark{3} and
%Eldon Tyrell\authorrefmark{4}}
%Telephone: (800) 555--1212, Fax: (888) 555--1212}
%\authorblockA{\authorrefmark{4}Tyrell Inc., 123 Replicant Street, Los Angeles, California 90210--4321}}

\maketitle

\begingroup
\renewcommand{\thefootnote}{}
\footnotetext{Correspondence to: bwang25@gmu.edu}
\endgroup

\begin{abstract}
\input{sections/0_abstract}
\end{abstract}

% Fig. 1 (teaser), single column. Caption: placeholder draft.
\begin{figure}[t]
  \centering
  \includegraphics[width=\columnwidth]{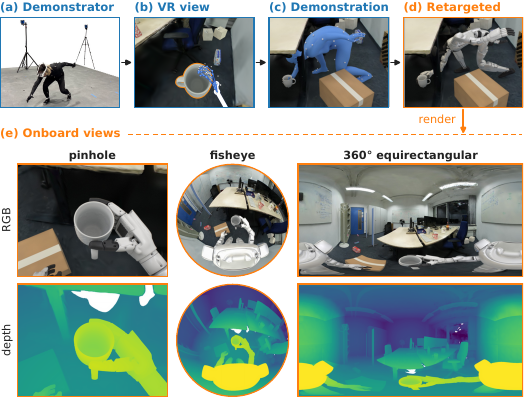}
    \caption{MTC 2.0 collects immersive human demonstrations and turns them into humanoid execution: (a) a human demonstrator performing tasks in VR environments while tracked by motion capture system, (b) the demonstrator's view of a reconstructed home in the VR headset, (c) the recorded demonstration, (d) its retargeted reference humanoid motion, and (e) RGB and depth rendered onboard at a later frame under three camera models.}
  \label{fig:teaser}
\end{figure}

\IEEEpeerreviewmaketitle

\section{Introduction}
\label{sec:intro}
\input{sections/1_introduction}

% Fig. 2: carries both fig:overview and fig:accurate. Caption: placeholder draft.
\begin{figure*}[t]
  \centering
  \includegraphics[width=\textwidth]{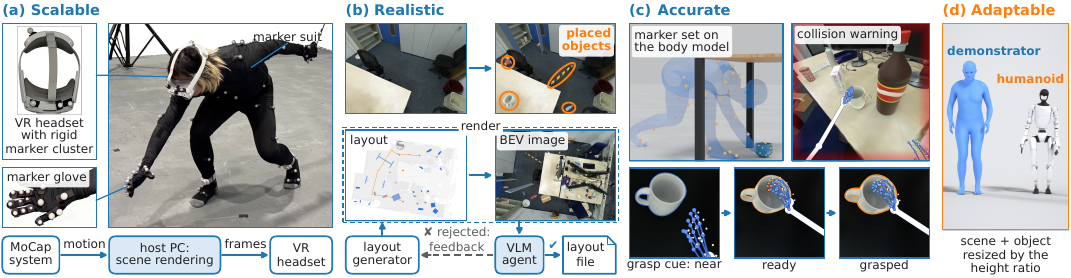}
  \caption{The MTC 2.0 collection system and its four design goals. (a) Scalable: a demonstrator in a marker suit and marker gloves sees the scene in a VR headset, streamed from a host PC; a rigid marker cluster on the headset aligns the MoCap and scene frames. (b) Realistic: a reconstructed home is populated with furniture obstacles and a task object. (c) Accurate: a body model with fingers is fitted to the markers; a detected grasp attaches the object to the hand, and visual cues replace haptic feedback. (d) Adaptable: the scene is resized to any humanoid's scale.}
  \label{fig:overview}\label{fig:accurate}
\end{figure*}

\section{Related Work}
\label{sec:related_work}
\input{sections/2_related_work}

\section{Method}
\label{sec:method}
\input{sections/3_method}

\section{Hypotheses and Evaluation Plan}
\label{sec:experiments}
\input{sections/4_experiments}

% \section{Conclusion}
% \label{sec:conclusion}
% \input{sections/5_conclusion}

%% Use plainnat to work nicely with natbib.

\bibliographystyle{unsrtnat}
\bibliography{references}

\end{document}

%% file: sections/0_abstract.tex
For humanoid robots to be deployed in cluttered real-world environments, they must tightly coordinate their whole-body movements with hand-object interactions---for example, crawling on the floor to reach an object under a sofa. Learning to perform such tasks from humans requires demonstrations that pair accurate environment geometry with whole-body motions, including articulated hand movements. Existing data collection systems struggle to acquire such data at scale: in-the-wild capture relies on egocentric video or wearable trackers, which suffer from noisy geometry estimation and sparse pose tracking, whereas high-precision motion capture is either scene-agnostic or relies on costly physical scene construction. To overcome these limitations, we introduce \ac{mtc} 2.0, a VR-based data collection system that immerses human demonstrators in everyday household environments synthesized from real-world reconstructions, while recording whole-body and hand motions via high-precision motion capture. To minimize the embodiment and viewpoint gaps between human demonstrations and target humanoids, \ac{mtc} 2.0 rescales the virtual environment according to the human-to-humanoid height ratio during data collection; after data collection, it can render visual observations on demand from arbitrary onboard camera viewpoints with the robot's own body in view. We further develop a motion retargeting and reinforcement learning pipeline that adapts individual human demonstrations collected by \ac{mtc} 2.0 into specialist whole-body humanoid policies capable of both collision-free locomotion and precise, contact-consistent hand-object interactions. We expect this system to substantially lower data collection costs and facilitate the training of generalist humanoid policies for real-world deployment, especially in cluttered and complex environments.

%% file: sections/1_introduction.tex
Learning from large-scale human motion datasets~\cite{amass} has enabled agile humanoid whole-body control. Because these datasets are scene- and object-agnostic, the resulting whole-body control policies remain confined to uncluttered settings. In contrast, real-world homes are densely cluttered and unstructured, and performing everyday tasks in such spaces requires robots to tightly coordinate whole-body locomotion with hand-object interactions. For example, when carrying a cup of water while stepping over floor obstacles, the robot must ensure foot clearance through whole-body motion while stabilizing its hand pose to keep the cup upright. Learning to satisfy these simultaneous scene and object constraints from human demonstrations therefore requires datasets that pair accurate scene geometry with coupled whole-body locomotion and hand-object interactions.

Virtual reality (VR)-based data collection systems~\cite{circle, locoVR} have emerged as a promising paradigm for capturing such datasets, combining human motion capture with exact-geometry virtual environments without physical construction. Despite this promise, existing VR-based systems fail to capture human demonstrations of coupled whole-body locomotion and hand-object interactions for humanoid tasks in reconstructed real-world home environments. Humanoid-focused platforms capture obstacle-aware whole-body locomotion, but omit hand-object interactions and rely on simplified, procedurally generated scenes rather than real-world home layouts with photorealistic appearance~\cite{mtc, passage}. Meanwhile, interaction-focused frameworks target virtual character animation rather than physical humanoids, using artist-designed scenes and manually annotated grasps~\cite{lingo}.

To this end, we introduce MTC 2.0, a VR-based data collection system that acquires coupled whole-body and hand-object demonstrations in cluttered home environments (Fig.~\ref{fig:teaser}). Rather than relying on purely generated layouts, we construct synthetic environments from real-world 3D reconstructions (ScanNet++~\cite{scannetpp}), preserving authentic room layouts, furniture, and visual appearances while procedurally placing extra obstacles. Within these scenes, we introduce graspable task objects whose ground-truth 6D poses are recorded frame by frame from the virtual scene---without physical markers or pose estimation---to serve as reference trajectories for downstream policy learning. To account for body-size differences between demonstrators and target humanoids~\cite{mtc, passage}, we scale the environment together with the objects by the demonstrator-to-humanoid height ratio so that demonstrators experience the scene at the target humanoid's scale. During capture, we track the human demonstrator using high-precision optical motion capture including finger-level hand tracking, and stream the motion into VR in real time. This allows demonstrators to see their own hands and interact with the task objects, which move with the tracked hand once grasped. 

After data collection, we convert each human demonstration into a state-based specialist humanoid policy rollout paired with visual observations---rendered photorealistically from arbitrary robot camera viewpoints via 3D Gaussian Splatting (3DGS) with the humanoid's own body visible~\cite{gaussianfactory}. Building on scene-aware motion retargeting for collision-free locomotion~\cite{mtc}, we handle hand-object interaction by treating the recorded 6D object pose as the interaction target and extracting grasp and release intent from finger-level hand tracking to determine robot-specific grasps, thereby bridging the morphological gap between human and humanoid hands. We then train this specialist policy in simulation via reinforcement learning to simultaneously track the retargeted whole-body motion and the interaction target, making it capable of both collision-free locomotion and precise, contact-consistent hand-object interactions. Rolling out this policy provides the robot motions used to render the visual observations.

To the best of our knowledge, MTC 2.0 is the first VR-based human demonstration data collection system for humanoid tasks that simultaneously captures whole-body motion and hand-object interactions in reconstructed real-world home environments. We expect it to lower data collection costs and provide robot actions with their corresponding visual observations to train generalist visuomotor policies.

%% file: sections/2_related_work.tex
\noindent \textbf{In-the-wild capture.} Egocentric cameras with wearable trackers~\cite{egohumanoid}, handheld interfaces~\cite{humanoidumi}, and monocular video reconstruction~\cite{videomimic} enable scalable data collection directly in real homes. However, whole-body motion is either omitted or estimated from sparse sensors and video, scene geometry is missing or reconstructed with noise, and accurate 6D object poses are unavailable.

\noindent \textbf{Motion capture in physical scenes.} Optical motion capture eliminates these estimation errors. Prior work builds physical scenes inside a capture studio~\cite{trumans, robomocap} or instruments a real apartment~\cite{acedata0}, tracking objects with attached markers. This accuracy comes at the cost of scene diversity: every new environment must be physically constructed or instrumented; for instance, ACE-Data-0~\cite{acedata0} covers only two scenes.

\noindent \textbf{Humanoid teleoperation.} Virtual scenes avoid physical construction. Teleoperating a simulated humanoid through a VR interface~\cite{oasis} provides exact geometry and, like real-world teleoperation~\cite{omnih2o}, directly records retargeting-free robot trajectories. However, every motion is executed by an underlying whole-body controller, bounding the collected data to what that controller can already perform—behaviors beyond its capabilities, such as crawling under furniture while carrying an object, cannot be captured.

\noindent \textbf{VR-based human demonstration capture.} Recording the demonstrator's own motion inside a virtual scene preserves exact geometry without physical construction and is not bounded by any robot controller. Yet existing systems each cover only part of what training humanoids for home tasks requires. CIRCLE~\cite{circle} and LocoVR~\cite{locoVR} lack interactive objects. LINGO~\cite{lingo} includes grasping, but relies on manually annotated grasp and release events in artist-designed scenes. MTC~\cite{mtc} and PASSAGE~\cite{passage} target humanoids, but use procedurally generated obstacles without object interactions. In contrast, MTC 2.0 combines reconstructed real-world homes, hand-object interactions with finger-level tracking and ground-truth 6D object poses, and capture matched to the scale of the target humanoid.

\noindent \textbf{From human demonstrations to humanoid policies.} Turning such demonstrations into executable policies requires motion retargeting followed by tracking in physics simulation. Interaction-preserving retargeting~\cite{omniretarget} maintains spatial relations among the body, objects, and the scene, while tracking policies with object-level rewards~\cite{resmimic, intermimic} reproduce object trajectories even from imperfect references. These methods assume demonstrations recorded with physical objects, where finger-object contacts are physically valid. VR demonstrations differ fundamentally: without physical contact—and given morphological differences between human and dexterous robot hands—raw finger trajectories cannot be directly retargeted, whereas ground-truth 6D object poses and grasp flags derived from tracked finger motion are available at every frame. Our pipeline leverages this structure by solving a robot-specific grasp from the demonstrator's palm placement on the object, extending the collision-free body retargeting of MTC~\cite{mtc} to the held object, and training a reinforcement learning policy in simulation to track the retargeted motion and the recorded 6D object pose.

%% file: sections/3_method.tex
MTC 2.0 collects human demonstrations targeting a new challenge for humanoids performing everyday tasks in real-world homes: whole-body obstacle avoidance amid household clutter, including while reaching or carrying objects.
To collect such demonstrations, we design the system around four goals illustrated in Fig.~\ref{fig:overview}, each corresponding to one of the following subsections:
\begin{itemize}
    \item \textbf{Scalable:} Adding scene layouts requires no physical construction.
    \item \textbf{Realistic:} Scenes are derived from real-world homes and populated with furniture obstacles rather than simplified obstacle courses, while tasks involve everyday objects.
    \item \textbf{Accurate:} The scene geometry, whole-body and finger motions, and object poses are all accurate and aligned in a common coordinate frame.
    \item \textbf{Adaptable:} Demonstrations are aligned to a specified target humanoid, with body scale matched during data collection, and robot actions and visual observations from onboard camera viewpoints generated afterward.
\end{itemize}

Unlike prior VR-based data collection systems~\cite{circle, locoVR, mtc, passage}, MTC 2.0 couples virtual environments in VR synthesized from real-world home reconstructions and high-precision motion capture (MoCap) covering both the full body and fingers.

\subsection{Scalable: VR Interface}
\label{sec:scalable}

The demonstrator wears a VR headset to view the virtual scene, allowing us to configure and scale data collection across diverse homes and layouts simply by loading digital scenes, without any physical construction. A host PC integrates real-time MoCap-tracked motion with the decimated scene mesh (Sec.~\ref{sec:realistic}) at the target humanoid's scale (Sec.~\ref{sec:adaptable}), rendering the combined view and streaming the frames to the VR device, which decouples the interface from specific headset models (tested on the PICO 4 Ultra and the Meta Quest 3). This real-time visual feedback allows the demonstrator to see their body and hand skeletons in VR and interact with virtual objects (Sec.~\ref{sec:accurate}).

\subsection{Realistic: Tasks and Scenes from Real-World Homes}
\label{sec:realistic}

Each task is defined by a natural-language instruction (e.g., ``pick up the cup under the table and place it on the shelf'') requiring the demonstrator to transport a task object from an initial location to a goal location through household clutter, combining whole-body obstacle avoidance with hand-object interactions. Accordingly, each scene comprises two elements: a static environment that provides obstacles and supporting surfaces, and a movable task object for hand-object interaction. 

The environment is derived from a real-world home reconstruction in ScanNet++~\cite{scannetpp}, from which we extract four representations: a decimated mesh for VR display, a collision mesh, supporting surfaces for object placement, and 3DGS representation~\cite{3dgs} for post-collection rendering (Sec.~\ref{sec:adaptable}); we also procedurally place furniture assets from ABO~\cite{abo} along the path between the initial and goal locations as extra obstacles. The task object is an everyday item from GSO~\cite{gso} or ABO~\cite{abo} placed at the instructed initial location, with both initial and goal locations sampled from the scene's supporting surfaces on shelves, on floors, and under tables. 

Following SAGE~\cite{sage}, the resulting layout is rendered into a bird's-eye view (BEV) image and reviewed by a vision-language model (VLM) agent which checks that the furniture placement is plausible; if rejected, the layout generator revises and regenerates the layout using the agent's feedback until the layout passes verification. Finally, all placed furniture, the task object, and their poses are saved into a layout file, allowing the scene to be reconstructed from public asset libraries for post-collection simulation and rendering (Sec.~\ref{sec:adaptable}).

% Fig. 3 (main figure). Caption: placeholder draft.
\begin{figure*}[t]
  \centering
  \includegraphics[width=\textwidth]{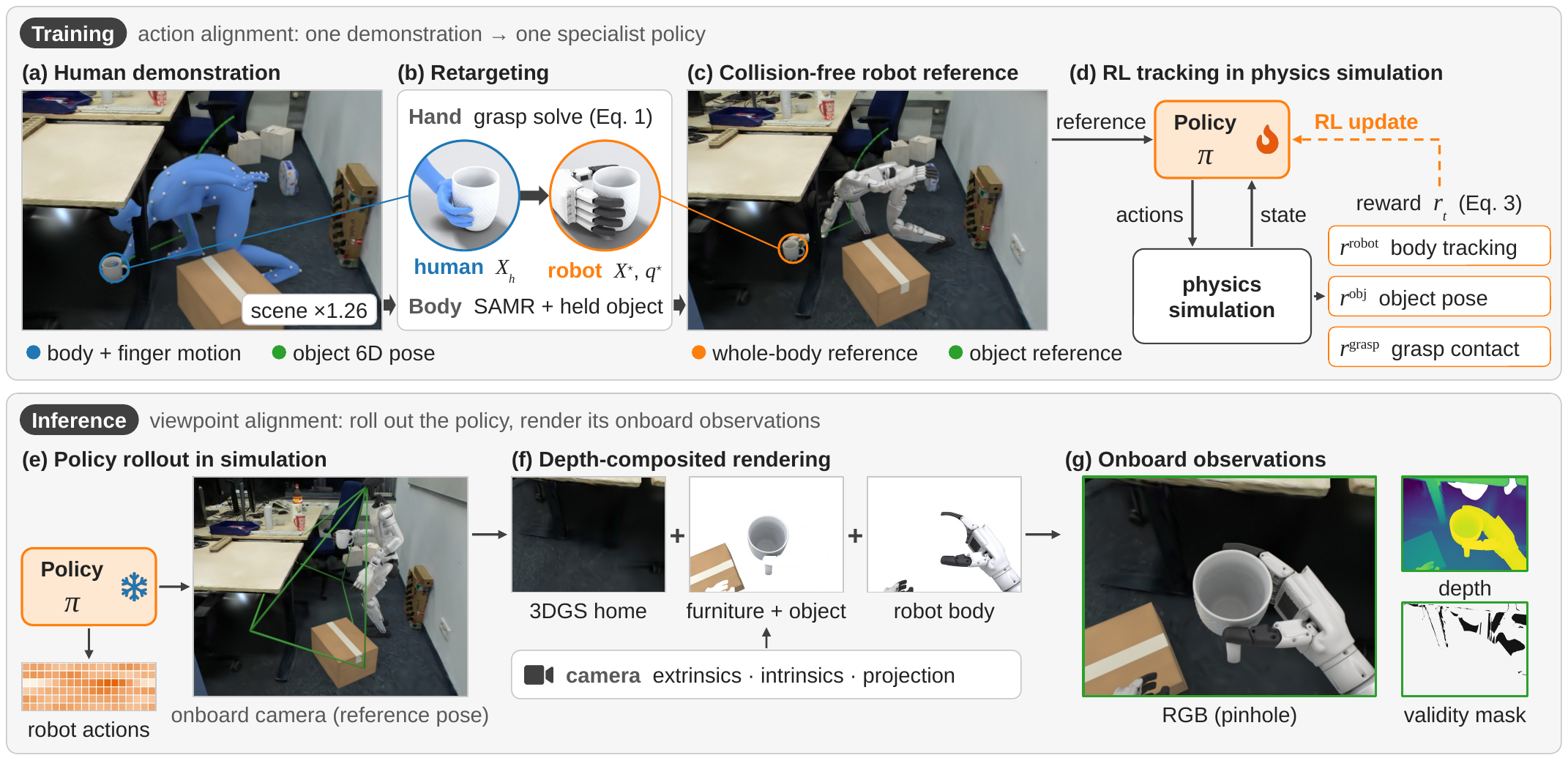}
  \caption{From one demonstration to a specialist policy rollout and its onboard observations. Training: (a) a recorded demonstration is (b) retargeted by solving the robot grasp from the demonstrator's palm placement (Eq.~\eqref{eq:grasp}) and the collision-free body motion with the held object, giving (c) the robot reference, which (d) a policy learns to track in physics simulation (Eq.~\eqref{eq:reward}). Inference: (e) the policy is rolled out, (f) each frame is depth-composited from the 3DGS home, the mesh-rendered furniture and task object, and the robot's own body, and (g) RGB, depth, and a validity mask are output. The pictures show a demonstration and its retargeted reference. Colors on human body and humanoid are for highlighting only; the actual rendering may use any color or texture scheme.}
  \label{fig:adaptable}
\end{figure*}

\subsection{Accurate: Scene, Body, and Object in One Frame}
\label{sec:accurate}

Each demonstration records the natural-language instruction, the scene and its layout file, the demonstrator's whole-body pose trajectory (including fingers), the 6D pose trajectory of the task object, a per-frame grasp flag, and the body scale factor used during collection (Sec.~\ref{sec:adaptable}), with all time-varying quantities expressed in the scene coordinate frame and time-synchronized. The scene geometry is accurate, as both the reconstructed home and every placed asset have exact meshes.

Whole-body and finger motions are captured by an optical marker-based MoCap system: the demonstrator wears a marker suit and marker gloves, and we fit a parametric human body model with articulated fingers to the labeled markers to obtain per-frame whole-body poses. A rigid cluster of markers mounted on the VR headset aligns the MoCap coordinate frame with the scene coordinate frame and synchronizes the clocks of the MoCap and VR systems.

Grasping is detected by a fingertip-distance heuristic: when the thumb and at least one other fingertip approach the task object surface and close, the object rigidly attaches to the hand and moves with it until the fingers open (Fig.~\ref{fig:accurate}). At grasp onset, the VR system locks the palm-to-object pose and then updates the virtual object's pose in real time from the tracked palm pose, providing visual feedback for natural manipulation while recording this exact pose.

VR provides no haptic feedback, so the demonstrator can neither touch the task object to grasp it nor feel when their body or a grasped object penetrates virtual geometry. To make these interactions perceptible, we add three visual cues (Fig.~\ref{fig:accurate}): the task object's outline changes color as the hand approaches and grasps it, a warning appears when a collision proxy shaped to the target humanoid and moving with the demonstrator intersects the scene, and a warning appears when the grasped object intersects the scene. We shape the collision proxy to the target humanoid rather than the demonstrator's physique because uniform scaling matches only height, leaving the scaled scene inconsistent for the target humanoid (Sec.~\ref{sec:adaptable}); as soon as a warning appears, the demonstrator adjusts their motion, resulting in fewer penetrations in the recorded demonstrations.

\subsection{Adaptable: Aligning Actions and Viewpoints to the Target Robot}
\label{sec:adaptable}

\subsubsection{Action alignment}
Aligning actions to the target humanoid (illustrated with the Unitree G1) proceeds in two stages: matching body scale during data collection, and converting each demonstration into a state-based specialist policy afterward (Fig.~\ref{fig:adaptable}). Following MTC~\cite{mtc}, we resize the displayed scene and task object during collection by the ratio of the demonstrator's height to the target humanoid's height, allowing the demonstrator to perform the task directly at the target humanoid's scale.

The resulting specialist policy must complete the same task by meeting two requirements: (i) the hand grasps the task object and moves it along the object's recorded pose trajectory, while (ii) the whole-body motion tracks the demonstrator and avoids collisions with the scene. To learn this policy, we first retarget the demonstration into reference trajectories (solving for the hand grasp first, and then the whole-body motion) and subsequently track these references via reinforcement learning.

% For hand retargeting, we do not directly copy finger motions for two reasons: human and robot hands differ in morphology, and without physical contact in VR, recorded finger poses may penetrate or hover above the object surface. Instead, the robot hand mimics the demonstrator's palm placement relative to the object subject to physical contact constraints.

For hand retargeting, direct kinematic transfer of human finger motions often results in invalid object contacts---such as surface penetration or floating fingers---due to morphological differences and the lack of physical feedback in VR. To address this, we preserve the demonstrator's intended grasp placement by matching the palm-to-object pose, while solving for feasible finger poses under physical contact constraints.

From hand tracking, we extract the demonstrator's grasp and release intent for each grasp event: the contiguous time window $\mathcal{G} = \{t_{\mathrm{on}}, \dots, t_{\mathrm{off}}\}$ over which the recorded per-step grasp flag $g_{t} \in \{0, 1\}$ equals 1 and the object moves with the demonstrator's hand; the set $\mathcal{K}$ of fingers used in the grasp; and the palm pose $\mathbf{X}_{h} \in \mathrm{SE}(3)$ at grasp onset $t_{\mathrm{on}}$, expressed in the object frame. To determine the robot-specific grasp, we parameterize it by the palm pose $\mathbf{X} \in \mathrm{SE}(3)$ (likewise expressed in the object frame) and finger joint angles $\mathbf{q}$, solving for a single time-invariant configuration $(\mathbf{X}^{\star}, \mathbf{q}^{\star})$ per grasp event:
\begin{equation}
\begin{aligned}
&(\mathbf{X}^{\star},\mathbf{q}^{\star}) = \arg\min_{\mathbf{X},\,\mathbf{q}}\ \underbrace{d(\mathbf{X},\mathbf{X}_{h})}_{\text{mimic the human palm}} \\
&\text{s.t.}\ \underbrace{\phi\big(\mathbf{X}\mathcal{H}(\mathbf{q})\big) \ge 0}_{\text{no penetration}},\ \underbrace{\phi\big(\mathbf{X}\mathbf{c}_{k}(\mathbf{q})\big) \le \epsilon,\ \forall k \in \mathcal{K}}_{\text{finger contact}},
\end{aligned}
\label{eq:grasp}
\end{equation}
where $d(\cdot,\cdot)$ measures pose distance as the squared position error plus the weighted squared orientation error, $\phi$ is the object's signed distance function defined in the object frame (positive outside), $\mathcal{H}(\mathbf{q})$ and $\mathbf{c}_{k}(\mathbf{q})$ denote points on the robot hand surface and the contact point on the $k$-th finger in the palm frame, and $\epsilon$ is the contact tolerance. Left-multiplying these points by $\mathbf{X}$ transforms them from the palm frame into the object frame, in which $\phi$ is evaluated. The resulting grasp is further validated via a holding check in physics simulation.

At each timestep $t \in \mathcal{G}$, the fingers hold $\mathbf{q}^{\star}$ while the robot's reference palm pose $\hat{\mathbf{T}}^{\mathrm{palm}}_{t}$ is determined by the recorded object pose $\hat{\mathbf{T}}^{\mathrm{obj}}_{t}$ and $\mathbf{X}^{\star}$:
\begin{equation}
\hat{\mathbf{T}}^{\mathrm{palm}}_{t} = \hat{\mathbf{T}}^{\mathrm{obj}}_{t}\,\mathbf{X}^{\star},\qquad t\in\mathcal{G},
\label{eq:bind}
\end{equation}
where hats denote reference quantities.

For whole-body retargeting, we extend scene-aware motion retargeting (SAMR) from MTC~\cite{mtc}, which tracks the demonstrator's body motion subject to scene clearance constraints, to account for the held object: it additionally tracks the palm references above and, during $\mathcal{G}$, treats the task object as part of the robot's collision body. Approach and release hand motions are regenerated around the solved grasp configuration.

Finally, for each demonstration, we train the specialist policy $\pi$ via reinforcement learning in physics simulation to maximize the expected discounted return of the per-step reward $r_{t}$. Following recent object-interaction tracking methods~\cite{resmimic, intermimic}, the policy tracks the whole-body reference trajectory and outputs residual finger actions on top of the finger reference, with $r_{t}$ augmenting the existing whole-body tracking reward $r^{\mathrm{robot}}_{t}$ by an object pose tracking term $r^{\mathrm{obj}}_{t}$ and a grasp contact term $r^{\mathrm{grasp}}_{t}$:
% \begin{equation}
% \begin{aligned}
% \pi^{\star} &= \arg\max_{\pi}\ \mathbb{E}_{\pi}\Big[\sum\nolimits_{t}\gamma^{t}\,r_{t}\Big], \\
% r_{t} &= r^{\mathrm{robot}}_{t} + r^{\mathrm{obj}}_{t} + r^{\mathrm{grasp}}_{t}, \\
% r^{\mathrm{obj}}_{t} &= w_{p}\,e^{-\|\Delta\mathbf{p}_{t}\|^{2}/\sigma_{p}^{2}} + w_{R}\,e^{-\Delta\theta_{t}^{2}/\sigma_{R}^{2}}, \\
% r^{\mathrm{grasp}}_{t} &= w_{c}\big(g_{t}\,c^{+}_{t} - (1-g_{t})\,c^{-}_{t}\big),
% \end{aligned}
% \label{eq:reward}
% \end{equation}
\begin{equation}
\begin{aligned}
&\pi^{\star} = \arg\max_{\pi}\ \mathbb{E}_{\pi}\Big[\sum\nolimits_{t}\gamma^{t}\,r_{t}\Big], \\
&r_{t} = r^{\mathrm{robot}}_{t} + r^{\mathrm{obj}}_{t} + r^{\mathrm{grasp}}_{t}, \\
&r^{\mathrm{obj}}_{t} = w_{p}\,e^{-\|\Delta\mathbf{p}_{t}\|^{2}/\sigma_{p}^{2}} + w_{R}\,e^{-\Delta\theta_{t}^{2}/\sigma_{R}^{2}}, \\
&r^{\mathrm{grasp}}_{t} = w_{c}\big(g_{t}\,c^{+}_{t} - (1-g_{t})\,c^{-}_{t}\big),
\end{aligned}
\label{eq:reward}
\end{equation}
where $\gamma$ is the discount factor, $r^{\mathrm{robot}}_{t}$ follows the whole-body tracking reward from BeyondMimic~\cite{beyondmimic} (as adopted in MTC~\cite{mtc}), $\Delta\mathbf{p}_{t}$ and $\Delta\theta_{t}$ are the position and orientation errors of the simulated task object relative to its reference trajectory, $c^{+}_{t}$ indicates contact forces on the thumb and at least one opposing finger, $c^{-}_{t}$ indicates any contact between the hand and the task object, and $w_{p}, w_{R}, w_{c}$ and $\sigma_{p}, \sigma_{R}$ are weighting and scaling hyperparameters.

%------------------------------------------------------------------------------------------

\subsubsection{Viewpoint alignment}
After data collection, we roll out the resulting specialist policy in physics simulation and render visual observations from the target humanoid's onboard cameras along the rollout (Fig.~\ref{fig:adaptable}). Users specify the camera mounting extrinsics, intrinsics, and projection model (pinhole, fisheye, or equirectangular for $360^{\circ}$ panoramas), allowing each demonstration to be rendered under arbitrary onboard camera configurations on demand.

Each frame is depth-composited from three components: the reconstructed home is rendered via the 3DGS representation from Sec.~\ref{sec:realistic}, supervised during training with depth rendered from the home reconstruction mesh; the placed furniture and task object are mesh-rendered at their simulated poses; and the robot's own body is rendered at its simulated configuration, following GaussianFactory~\cite{gaussianfactory}. Alongside RGB, the renderer outputs depth and a per-pixel validity mask flagging pixels that are not covered by the 3DGS training views or where the 3DGS depth still disagrees with the mesh depth.

%% file: sections/4_experiments.tex
\label{sec:eval}

We plan to evaluate MTC~2.0 around three questions, hypothesizing an affirmative answer to each, with current preliminary results obtained in simulation.

\textbf{Question 1.} \textit{Can demonstrations collected with MTC~2.0 be converted into specialist policies on the target humanoid that complete the same task?} We will collect a dataset of demonstrations across multiple reconstructed homes and tasks, and convert them into specialist policies for different humanoid embodiments in simulation. We will report task success rates, together with two ablations: omitting body-scale matching during collection and disabling visual penetration warnings.

\textbf{Question 2.} \textit{Do visual observations rendered along the specialist policy's rollouts suffice to train visuomotor policies under different onboard camera configurations?} In a preliminary test on a reconstructed scene, supervising 3DGS training with depth rendered from the home reconstruction mesh reduced the 3DGS geometric error on textureless regions from approximately $10\,\text{cm}$ to $1\,\text{cm}$. We will compare the task success rates of visuomotor policies trained per demonstration from observations rendered under three onboard camera projection models (pinhole, fisheye, and equirectangular) against a baseline trained from the demonstrator's headset viewpoint.

\textbf{Question 3.} \textit{Does training on more MTC~2.0 demonstrations yield a policy that performs whole-body obstacle avoidance amid household clutter in unseen homes, and does its performance keep improving as data grows?} For a fixed task, we will train a single policy on demonstrations collected across increasing numbers of homes and object instances and measure its task success rate in held-out homes with held-out objects.

Affirmative answers to these three questions form the prerequisites for the intended downstream use of MTC~2.0: scaling data collection for diverse everyday tasks across varied environments to train a visuomotor humanoid policy capable of reliably performing these tasks in unseen, cluttered real-world spaces, which is left for future work.

Even if these questions yield negative answers, we expect the VR-based design philosophy of MTC~2.0 to substantially reduce the prohibitive cost of setting up physical environments during data collection, offering a scalable approach without compromising data accuracy. Moving forward, we plan to leverage MTC~2.0 to collect a dataset of everyday tasks across diverse homes. We anticipate that this dataset will provide high-quality human-environment interaction data with accurate geometric relationships, thereby facilitating future research on enabling humanoids to perform everyday tasks in unstructured domestic environments.